\documentclass[11pt]{article}
\usepackage[final]{acl}
\usepackage{times,latexsym}
\usepackage[T1]{fontenc}
\usepackage[utf8]{inputenc}
\usepackage{microtype,inconsolata}
\usepackage{graphicx,booktabs,array,amsmath,amssymb,xcolor,xfp,tabularx}
\usepackage{placeins,needspace,dblfloatfix}
\newcommand{\swfill}{Summary+WitnessFill-2,048}
\newcommand{\full}{Full history}

\definecolor{metricfill}{HTML}{92C6BE}
\definecolor{metrictrack}{HTML}{E9EEF0}
\definecolor{metricink}{HTML}{142F36}
\newlength{\metricwidth}
\newcommand{\metercell}[4]{%
  \leavevmode\rlap{\textcolor{metrictrack}{\rule[-2.6pt]{\metricwidth}{11.6pt}}}%
  \rlap{\textcolor{metricfill}{\rule[-2.6pt]{\fpeval{((#1)-(#3))/((#4)-(#3))}\metricwidth}{11.6pt}}}%
  \makebox[\metricwidth][c]{\color{metricink}#1#2}}
\newcommand{\winval}[1]{\metercell{#1}{K}{0}{320}}
\newcommand{\stepval}[1]{\metercell{#1}{}{0}{700}}
\newcommand{\inputval}[1]{\metercell{#1}{}{300}{550}}
\newcommand{\hourval}[1]{\metercell{#1}{}{2}{4.5}}
\newcommand{\trainval}[1]{\metercell{#1}{}{.328}{.350}}
\newcommand{\devval}[1]{\metercell{#1}{}{.3655}{.3675}}

\newcommand{\bcbar}[1]{\metercell{#1}{\%}{15}{21.5}}
\newcommand{\dsfbar}[1]{\metercell{#1}{\%}{50}{66}}

\newcommand{\dsbar}[1]{\metercell{#1}{\%}{37}{43}}
\newcommand{\jointbar}[1]{\metercell{#1}{\%}{26.5}{31.5}}
\newlength{\compactmetricwidth}
\newcommand{\compactmetercell}[4]{%
  \leavevmode\rlap{\textcolor{metrictrack}{\rule[-2.3pt]{\compactmetricwidth}{10.2pt}}}%
  \rlap{\textcolor{metricfill}{\rule[-2.3pt]{\fpeval{((#1)-(#3))/((#4)-(#3))}\compactmetricwidth}{10.2pt}}}%
  \makebox[\compactmetricwidth][c]{\color{metricink}#1#2}}
\newcommand{\bcsmallbar}[1]{\compactmetercell{#1}{\%}{15}{21.5}}
\newcommand{\bcubar}[1]{\compactmetercell{#1}{\%}{0}{8}}
\newcommand{\bcturnbar}[1]{\compactmetercell{#1}{}{60}{120}}
\newcommand{\bccallbar}[1]{\compactmetercell{#1}{}{60}{120}}
\newcommand{\dssmallfbar}[1]{\compactmetercell{#1}{\%}{50}{66}}
\newcommand{\dsusmallbar}[1]{\compactmetercell{#1}{\%}{0}{8}}
\newcommand{\dscallsmallbar}[1]{\compactmetercell{#1}{}{15}{62}}
\newcommand{\dssmallbar}[1]{\compactmetercell{#1}{\%}{37}{43}}
\title{Preserving Action Supervision in Long Agent Trajectories\\with Summary--Witness Compression}
\author{
\textbf{Tai An\thanks{Corresponding author.}, Lianrun Zhang, Yifei Yang, Yicheng Shan, Weihua Chen, Wei Tang} \\
Ant Group \\
{\scriptsize\texttt{antai.an@antgroup.com, zhanglianrun.zlr@antgroup.com, congyi.yyf@antgroup.com,}} \\
{\scriptsize\texttt{shanyicheng.syc@antgroup.com, maijia.cwh@antgroup.com, tangwei.tang@antgroup.com}}
}
\hypersetup{pdftitle={Preserving Action Supervision in Long Agent Trajectories with Summary-Witness Compression},pdfauthor={Tai An, Lianrun Zhang, Yifei Yang, Yicheng Shan, Weihua Chen, Wei Tang}}

\begin{document}
\maketitle

\begin{abstract}
Long agentic trajectories make supervised fine-tuning expensive because history grows faster than useful supervision. We conduct our experiments in agentic SFT and introduce Summary--Witness, a causal history-compression algorithm that rewrites retired tool history into a compact state \emph{Summary} and source-grounded \emph{Witness} excerpts, while keeping recent interactions and their supervision targets available. The Summary+Witness combination is the strongest compressed strategy in our comparison: Summary+WitnessFill-2,048 attains the highest joint average while matching or exceeding the 256K full-history reference when all rounds are averaged. On a node with 16 Huawei accelerators running the TorchTurbo post-training engine, the 64K run uses SP4/DP4 and the 256K run uses SP8/DP2. Under this paired setup, the paired 64K run uses 46.37 GiB per device versus 52.91 GiB for full history, while training takes 4.169 versus 4.108 hours. These results make structured history compression a practical heuristic for larger-model post-training: when memory is constrained, a shorter training window can reduce peak memory while retaining downstream performance at nearly unchanged wall-clock cost.
\end{abstract}

\section{Introduction}
Long agentic demonstrations interleave assistant reasoning, tool calls, web observations, failed leads, and final answers. Full-history supervised fine-tuning keeps all of this context available to every later target, but the history can grow faster than the useful supervision it contributes. Retired observations often repeat page content, intermediate search results, or already-resolved leads. A larger window therefore increases both the resource burden and the difficulty of learning from a long, redundant training view.

This opportunity has motivated recent work on context compression and memory interfaces. Such methods introduce a representation risk. A summary may preserve that a question remains open while dropping the URL that makes the next action possible. A verbatim excerpt may preserve the URL while omitting why it matters. Either failure can change the state from which a later action is learned, which is especially important for agentic SFT because a student can leave the teacher trajectory after one different search decision.

We ask whether a long demonstration can be segmented into shorter training records while retaining the original assistant targets and a useful representation of retired history. Our design separates two roles. A Summary carries state, findings, open questions, and ruled-out leads. A Witness carries source-verifiable text for exact entities, URLs, numbers, and qualifications. Both are constructed only from exchanges before the cut. Recent exchanges remain verbatim, and the target actions are inherited from the original demonstration. The resulting 64K training view keeps the causal structure of the trajectory while replacing bulky retired history with a compact state-and-evidence interface.

Our experiments show that Summary+Witness compression can match or exceed full-history downstream behavior with a shorter training view, lower per-device memory, and nearly unchanged wall-clock time. The result shows that a bounded causal view can retain the same supervised target inventory and supports structured history compression as a practical memory-saving option for agentic post-training.

We make three contributions.
\begin{enumerate}
\item We introduce a causal history-compression algorithm for agentic SFT. It rewrites retired history into a structured Summary and source-grounded Witness, enabling shorter training views while keeping the supervised target positions and temporal order unchanged.
\item We provide a recipe-level study under equal target exposure and one complete epoch. The study separates truncation, extractive memory, Summary, Witness, and hybrid Summary--Witness choices, and makes their budget semantics explicit.
\item We show that the Summary+Witness combination can match or exceed full-history behavior with a shorter, state-and-evidence-focused training view.
\end{enumerate}

\section{Related Work}

\subsection{Agentic SFT and long-context training}
Agentic SFT teaches how to query, inspect, revise, and stop from multi-step tool trajectories \citep{wu2025webdancer,chu2026redsearcher}. ReAct and subsequent web-search agents established the use of interleaved reasoning, actions, and observations \citep{yao2023react}. Recent systems scale this recipe with longer trajectories and stronger readers. These systems make the history representation part of the learned policy interface.

Long-context training work studies attention efficiency, sequence parallelism, packing, position handling, and long-range supervision \citep{dao2022flashattention,zheng2025whenlong}. ProLong shows that shorter SFT contexts can still support long-context task performance when the evaluation covers genuine long-range behavior, while ChunkFlow shows that chunk size makes peak memory predictable but scheduling still controls end-to-end speed \citep{gao2025prolong,yuan2025chunkflow}. Context management systems reduce repeated observations by masking, session boundaries, or summaries \citep{lindenbauer2025masking,xie2026quest,du2026openseeker}. AgentFold and ReSum also make memory operations explicit in the agent trajectory \citep{ye2025agentfold,wu2025resum}. Our intervention happens during student-data construction. The deployed student keeps its normal tools, and the original action targets remain the supervision set.

\subsection{Post-training systems and long-context infrastructure}
TorchTurbo\footnote{Ant Group\textquotesingle s open-source post-training engine. \url{https://github.com/inclusionAI/TorchTurbo}} is a post-training engine for SFT, RL, CPT, and DPO. It combines FSDP2, expert parallelism, and Ulysses sequence parallelism for large-model training \citep{torchturbo2026}. We use its post-training interface and Huawei accelerator sequence-parallel runtime for the paired memory and wall-clock measurement. TorchTurbo is infrastructure rather than a compression baseline. Its role here is to measure the complete recipe, including parallel layout and optimizer behavior, while Summary--Witness remains an orthogonal data-construction intervention.

\subsection{Context compression and memory interfaces}
Recent agent-memory work makes the harness a policy-facing memory interface. ReadAgent combines gist memories with look-up actions, while PRISM uses structured memories for incremental long-range reasoning \citep{lee2024readagent,jayalath2025prism}. ContextWeaver retains dependency paths and validation feedback, and ProMem argues that one-shot summaries need recurrent self-questioning to recover omissions \citep{wu2026contextweaver,yang2026promem}. AgeMem treats storing, retrieving, updating, summarizing, and discarding as learned memory operations \citep{yu2026agemem}. These results motivate our separation of state from recoverable evidence. Summary--Witness is an offline counterpart: Summary carries state and open dependencies, Witness carries source-verifiable literals, and recent interactions remain verbatim. We do not train an online memory policy or a recovery mechanism after a learner deviation. WEBAGENT-R1 provides a complementary online view by learning from multi-turn web-agent experience \citep{bai2025webagentr1}.

\subsection{Evidence-preserving compression}
Compression methods differ in what they preserve. Extractive and abstractive retrievers optimize relevance or answer quality \citep{xu2024recomp}. Learned compressors encode observations into latent or task-conditioned representations \citep{chen2026coact,liu2026latenttools,zou2026loha}. Source-aware systems emphasize handoff and recoverability of evidence \citep{zheng2026handoff}. We combine an abstractive state record with verbatim, offset-traceable passages. This lets us measure both state visibility and exact evidence retention.

Behavior cloning also faces distribution shift when a learner leaves a teacher trajectory. DAgger collects supervision on learner-induced states \citep{ross2011dagger}. On-policy distillation and agent correction methods address the same issue by adding experience after the deviation \citep{li2026daggeragents,fan2026caps}. Our segmentation experiment does not create such corrections. It tests a more limited question: whether a shorter causal history can train the original action sequence well enough to produce a capable search agent under repeated live evaluation.

\paragraph{Positioning.}
Taken together, prior work optimizes different interfaces. Model and runtime mechanisms reduce the cost of processing long contexts, memory agents learn what to retain at inference time, compressors retrieve or rewrite information for a downstream answer, and off-policy methods add labels after learner deviations. Our question is orthogonal: can an offline, causal transformation of teacher histories make agentic SFT cheaper without changing the supervised action sequence? Summary--Witness addresses this gap by combining an abstractive state record with source-grounded evidence under an explicit token budget. It is a data-construction intervention rather than an online memory policy, so its cost--quality trade-off can be measured directly with fixed-history CE, peak memory, wall-clock training, and live agentic evaluation.

\section{Summary--Witness Compression}
\label{sec:method}
Agentic SFT examples are structured interaction traces rather than flat text strings. Each later action is supervised under a state formed by the task, previous reasoning, tool calls, and tool observations. As a trajectory grows, repeated observations consume the context window, while removing an old observation can change the state from which the next action is learned. The compression target is therefore a training view of history, not the action labels themselves.

We separate historical context into a recent verbatim suffix and a bounded representation of retired exchanges. The Summary records state, findings, open questions, and ruled-out leads. The Witness recovers exact source text when a URL, identifier, number, or qualification is fragile under summarization. This factorization gives a concrete meaning to preserving action supervision. Across each source trajectory, the compressed records retain the original assistant-target inventory and temporal order. A short-window method may place those targets in more records than the full-history recipe, while only the representation of retired history changes.

For notation, we write one agentic training trajectory as an ordered sequence of task, reasoning, action, and observation events:
\begin{equation}
\tau=(u,z_1,a_1,o_1,\ldots,z_T,a_T,o_T).
\label{eq:trajectory}
\end{equation}
Here $u$ is the task, $z_t$ is assistant reasoning, $a_t$ is a tool action, and $o_t$ is the resulting observation. We split $\tau$ only at complete exchanges. For record $j$, $N_j$ denotes the new exchanges, $\mathcal{T}_j$ the assistant-target token positions inside those exchanges, $R_j$ a verbatim suffix of recent exchanges, and $D_j$ the earlier retired exchanges. A method $m$ constructs $M_m$; the student sees
\begin{equation}
X_j=[u\,;\,M_m\,;\,R_j\,;\,N_j], \qquad |X_j|\leq B.
\label{eq:view}
\end{equation}
Only assistant targets at positions $\mathcal{T}_j$ contribute to the loss. Replayed history is masked. Short-window methods share the same cuts and target mask. Across all methods, the source-trajectory target inventory and temporal order are unchanged. The supervised objective for record $j$ is therefore
\begin{equation}
\mathcal{L}_{m,j}(\theta)=-\sum_{t\in\mathcal{T}_j}\log p_\theta(y_t\mid X_{j,<t}),
\label{eq:target-loss}
\end{equation}
where $y_t$ is inherited from the original trajectory. The construction changes the conditioning view $X_j$ and leaves the target sequence in this sum unchanged. This is a supervision invariant, not a claim that the conditional distribution is unchanged.

\subsection{Summary state}
A Qwen3.5-35B-A3B teacher \citep{qwen2026teacher} reads the task and the completed retired exchanges. It writes a structured record of facts, open questions, and discarded leads, with source-message references. Evidence and Decision prompts emphasize different fields, but both are rendered into the same bounded history slot. The teacher never sees a future action, future observation, or final answer from the current record.

\subsection{Verbatim Witness evidence}
At each causal cut, Typed Anchor Selection (TAS) follows three deterministic steps. First, it extracts candidate spans from retired tool observations and records each span's source message and character offsets. Second, it marks literals that occur in the retired prefix but are absent from the task, Summary, and recent suffix. Let $Q_j$ be the terms from the task and the string arguments of the last two completed tool calls, let $T(c)$ be the terms in candidate $c$, and let $A_j(c)$ be the missing anchors supplied by $c$. The fixed score is
\begin{equation}
s_j(c)=2\,|T(c)\cap Q_j|+\sum_{a\in A_j(c)}\omega_{\mathrm{type}(a)},
\label{eq:witness-score}
\end{equation}
with anchor weights 4, 3, 3, 2, and 1 for URL, path, identifier, key--value, and number anchors. Third, TAS visits the top 256 candidates in score order and accepts at most eight non-overlapping spans. A span must add a new anchor, fit both the Witness cap and the shared history slot, and avoid text already present in the protected context. Accepted spans are emitted in source order after the Summary. TAS is deterministic and auditable. It selects exact source text rather than replaying whole transactions, and it does not certify that every selected span supports every relation stated in the Summary.

\begin{figure*}[t]
\centering
\includegraphics[width=\textwidth]{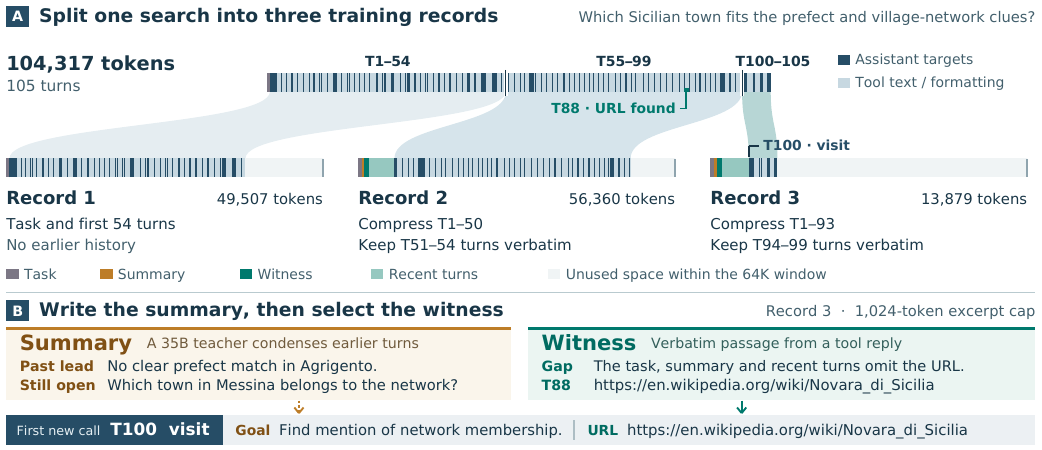}
\caption{A causal cut turns one long search into three 64K training records. The Summary carries the open state, the Witness restores a source URL from the retired prefix, and the recent suffix remains verbatim. Assistant targets are inherited from the original trajectory.}
\label{fig:method}
\end{figure*}

Figure~\ref{fig:method} gives a concrete example. A single 105-turn search is cut at complete exchanges into three records. The first record contains the task and early turns, the second replaces retired turns with a bounded Summary while replaying the recent suffix, and the third uses a Witness to recover a source URL needed by a later visit. In the audited cut, the Summary states that the village-membership question is still open, while the Witness restores the exact Novara di Sicilia URL from an earlier tool reply. The target actions at T100--T105 are unchanged in all rows. The example is illustrative rather than a claim that every URL survives every budget.

\subsection{Budgeted variants}
\begin{table*}[!t]
\centering\small\setlength{\tabcolsep}{4pt}
\begin{tabular}{@{}p{.30\textwidth}p{.10\textwidth}p{.56\textwidth}@{}}
\toprule
Paper method & Window & History allocation \\
\midrule
\full{} & 256K & complete history \\
HardCut & 64K & no retired memory \\
Slim-512 & 64K & recent suffix + 512-token extractive payload \\
Summary+Slim-512 & 64K & Summary 2,048 + separate Slim 512 payload \\
Witness-512/768/1,024 & 64K & Witness cap 512/768/1,024 \\
Summary+Witness-512/768/1,024 & 64K & shared $H=2{,}048$; Witness cap $w=512/768/1,024$ \\
Summary+WitnessFill-2,048 & 64K & shared slot; frozen $w=768$ prefix + residual fill \\
\bottomrule
\end{tabular}
\caption{Paper-facing method names and budget allocations. Slim-512 is an extractive baseline without teacher Summary or Witness ranking. Summary+Slim-512 is an additive diagnostic; its two payloads do not share the Summary+Witness slot. Fixed Summary+Witness variants generate Summary first, then select Witness passages with cap $w$ inside $H=2{,}048$. Fill reuses the frozen $w=768$ prefix and fills the remaining shared slot.}
\label{tab:methods}
\end{table*}

Summary and Summary+Slim-512 are retained as diagnostic ablations for a complete round-level audit. The proposed compression family is Witness and Summary+Witness, with the residual-fill variant as its adaptive extension.

For a fixed Summary+Witness variant, Summary is frozen before Witness selection. The index $j$ identifies a segment or training record, with $j=1,\ldots,J$, where $J$ is the total number of records. The symbol $u$ is the original user task and instructions. The retired exchanges before the cut are $D_j$; $S_j$ and $W_j$ are the serialized Summary and Witness blocks built from $D_j$. The recent verbatim suffix is $R_j$, and $N_j$ is the complete set of new exchanges assigned to record $j$. The serialized student input is $X_j$. The symbols $|u|$, $|S_j|$, $|W_j|$, $|R_j|$, and $|N_j|$ denote rendered block token counts. $\delta_{\mathrm{fmt}}$ counts any outer separators, message delimiters, and system wrappers not assigned to a block. The shared history budget is $H=2{,}048$, the Witness cap is $w$, and $B$ is the model window. The three constraints are
\begin{equation}
\begin{aligned}
|S_j|+|W_j| &\le H,\\
|W_j| &\le w,\\
|X_j| &= |u|\!+\!|S_j|\!+\!|W_j|\!+\!|R_j|\!+\!|N_j|\\
&\quad+\delta_{\mathrm{fmt}}\!\le\! B .
\end{aligned}
\label{eq:budget}
\end{equation}
The first line limits the shared Summary--Witness slot. The second line limits the Witness portion within that slot. The third line keeps the complete serialized input inside the student window. Summary is serialized first. For Fill, if the frozen prefix occupies $P$ rendered tokens, additional evidence can use at most $H-P$ tokens. Fill therefore uses unused space in the same slot; it does not create a second Witness budget.

This construction preserves three things by design: the chronological cut, the assistant-target inventory, and the recent verbatim suffix. It can still lose a literal URL, a numerical qualification, or the relation between a fact and the decision it supports. Summary is intended to preserve the relation and current state. Witness is intended to make a fragile literal recoverable. The downstream comparison tests whether this division is useful in aggregate, rather than assuming that either component is sufficient on its own.

The design goal is a constrained cost--capability choice. If $Q(m)$ denotes a downstream quality estimate and $C(m)$ the measured training cost, a deployment can prefer the least costly method that stays within an accepted tolerance of the full-history reference:
\begin{equation}
\begin{aligned}
 m^\star&=\arg\min_m C(m)\\
 \text{subject to}\quad&Q(m)\geq Q(\mathrm{full})-\epsilon .
\end{aligned}
\label{eq:selection}
\end{equation}
Here $\epsilon$ is chosen before deployment. We use this criterion as a reporting lens. We do not optimize $Q$ or infer a unique optimum from the current aggregate rounds.

\begin{figure*}[!t]
\centering
\begin{minipage}{\textwidth}
\centering\small\setlength{\tabcolsep}{3pt}
\begin{tabular}{@{}lrrrrrr@{}}
\toprule
Method & Window & Updates & Input (M tokens) & Hours & Train16 CE & Dev64 CE \\
\midrule
\full{} & \winval{256} & \stepval{113} & \inputval{470.647} & \hourval{4.108} & \trainval{.346775} & \devval{.365697} \\
HardCut & \winval{64} & \stepval{523} & \inputval{474.473} & \hourval{3.843} & \trainval{.345217} & \devval{.367148} \\
Summary & \winval{64} & \stepval{557} & \inputval{508.956} & \hourval{4.301} & \trainval{.333966} & \devval{.366130} \\
Summary+Witness-768 & \winval{64} & \stepval{561} & \inputval{512.982} & \hourval{4.169} & \trainval{.340152} & \devval{.365797} \\
\swfill{} & \winval{64} & \stepval{565} & \inputval{516.199} & \hourval{4.191} & \trainval{.340115} & \devval{.365615} \\
\bottomrule
\end{tabular}
\captionof{table}{Verified one-epoch training and fixed-history CE values. Train16 CE and Dev64 CE are token-weighted cross-entropies on the fixed 16-group training audit and 64-group stratified development audit, respectively. Input counts non-padding tokens, including repeated context. The paired memory and wall-clock values use a representative 64K compressed row under the shared SP4/DP4 layout; Fill-2,048 is listed with its own training and CE values.}
\label{tab:training}
\end{minipage}

\includegraphics[width=\textwidth]{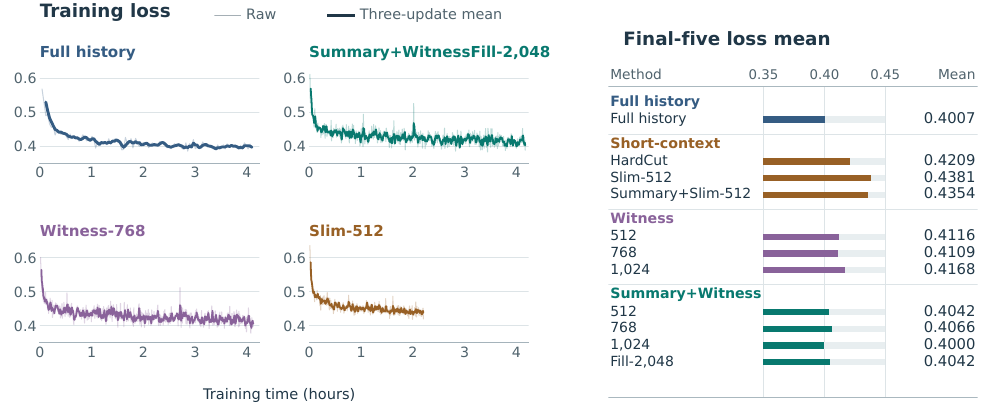}
\caption{Training loss over one epoch. Faint traces show individual updates, and dark traces show a three-update mean for four representative trained methods. The right panel reports the mean of the final five raw updates for every plotted trained run on one common scale; the untrained Base reference is excluded.}
\label{fig:loss}
\end{figure*}

\section{Experimental Design}
\label{sec:design}
We train Qwen3.5-4B \citep{qwen2026model} with TorchTurbo for one epoch on 7,710 demonstrations from a public REDSearcher-derived corpus \citep{chu2026redsearcher}. The full corpus contains 8,525 trajectories, split by opening question into 7,710 training, 420 development, and 395 held-out records. Base is the untouched pretrained Qwen3.5-4B checkpoint. It receives no SFT update and is included only as an untrained reference. Full history and every compressed method use seed 42, BF16, a constant learning rate of $6.25\times10^{-6}$, and the same original assistant target inventory. The 64K runs use sequence parallelism 4 and data parallelism 4 (SP4/DP4) on 16 Huawei accelerators. \full{} uses a 256K window with sequence parallelism 8 and data parallelism 2 (SP8/DP2) on the same devices because the longer sequence requires a larger sequence-parallel degree. These are complete training recipes, so we report their update counts and memory measurements rather than treating window size as the only changed factor.

Our evaluation uses fixed 120-question subsets from BrowseComp \citep{wei2025browsecomp} and DeepSearchQA \citep{gupta2026deepsearchqa}. We report fully-correct accuracy with 120 as the denominator, and an unanswered attempt counts as incorrect. DeepSearchQA F1 is reported as a partial-credit diagnostic alongside fully-correct accuracy. Each Avg is the arithmetic mean of the accepted round-level aggregates, while the symmetric trimmed mean removes the two highest and two lowest aggregates and averages the remaining four as a robustness analysis. $U\% = 100\times(\text{unanswered attempts}/120)$ for one round. BrowseComp additionally reports Turns and Calls/q, while DeepSearchQA reports F1, U\%, and Calls/q. An unanswered attempt has no valid final answer before termination; it is distinct from an answered-but-wrong attempt, although both count as incorrect in fully-correct Avg. All methods use the same student checkpoint, data split, seed, learning rate, evaluator, question sets, prompts, acceptance rules, and aggregation. The eight evaluation rounds are repeated evaluator runs, not independent training seeds. Base is the untouched checkpoint and receives no SFT update. This gives a controlled, reproducible comparison. Absolute scores can depend on tool availability and the evaluation environment, so we interpret them as matched comparisons rather than universal claims about benchmark level.

For fixed-history CE, Train16 is a fixed audit of 16 training question groups with 106,996 target tokens, and Dev64 is a fixed stratified audit of 64 development question groups with 471,001 target tokens. Both use the same uncompressed histories and target suffixes for every checkpoint. Train16 CE and Dev64 CE are token-weighted mean negative log-likelihoods, computed from FP32 reference log probabilities after the BF16 forward pass. CE serves as a common next-token diagnostic and does not replace interactive evaluation.

\section{Results}
\label{sec:results}
\subsection{Round-level downstream scores}
Table~\ref{tab:downstream} gives the descriptive ranking across both suites. Table~\ref{tab:suite-rounds} reports the suite-specific scores, unanswered rates, interaction fields, and individual evaluation runs.

\begin{table*}[!t]
\centering\small\setlength{\tabcolsep}{1.8pt}\renewcommand{\arraystretch}{1.0}
\begin{tabular*}{\textwidth}{@{\extracolsep{\fill}}c l c c c c c@{}}
\toprule
Rank & Method & \multicolumn{1}{c}{BrowseComp} & \multicolumn{2}{c}{DeepSearchQA} & \multicolumn{2}{c}{Joint}\\
\cmidrule(lr){3-3}\cmidrule(lr){4-5}\cmidrule(lr){6-7}
& & \multicolumn{1}{c}{Avg (\%)} & \multicolumn{1}{c}{F1} & \multicolumn{1}{c}{Avg (\%)} & \multicolumn{1}{c}{Trimmed Avg (\%)} & \multicolumn{1}{c}{\textbf{Avg (\%)}}\\
\midrule
1  & \mbox{Summary+WitnessFill-2,048} & \bcbar{21.04} & \dsfbar{61.69} & \dsbar{41.35} & \jointbar{31.25} & \textbf{\jointbar{31.20}} \\
2  & \mbox{Witness-512}              & \bcbar{20.21} & \dsfbar{61.79} & \dsbar{42.19} & \jointbar{31.18} & \textbf{\jointbar{31.20}} \\
3  & \mbox{Witness-768}              & \bcbar{20.52} & \dsfbar{60.66} & \dsbar{41.67} & \jointbar{31.04} & \textbf{\jointbar{31.09}} \\
4  & \mbox{Summary+Witness-1,024}     & \bcbar{20.21} & \dsfbar{60.96} & \dsbar{41.77} & \jointbar{30.83} & \textbf{\jointbar{30.99}} \\
5  & \mbox{Summary+Witness-768}       & \bcbar{20.52} & \dsfbar{59.24} & \dsbar{40.31} & \jointbar{30.56} & \textbf{\jointbar{30.42}} \\
6  & \mbox{Full history}              & \bcbar{20.31} & \dsfbar{58.04} & \dsbar{40.42} & \jointbar{30.21} & \textbf{\jointbar{30.36}} \\
7  & \mbox{Summary+Witness-512}       & \bcbar{20.52} & \dsfbar{59.60} & \dsbar{39.69} & \jointbar{30.07} & \textbf{\jointbar{30.10}} \\
8  & \mbox{Slim-512}                  & \bcbar{19.79} & \dsfbar{59.35} & \dsbar{40.21} & \jointbar{29.72} & \textbf{\jointbar{30.00}} \\
9  & \mbox{Witness-1,024}              & \bcbar{17.19} & \dsfbar{61.79} & \dsbar{41.77} & \jointbar{29.44} & \textbf{\jointbar{29.48}} \\
10 & \mbox{HardCut}                    & \bcbar{19.17} & \dsfbar{56.45} & \dsbar{38.96} & \jointbar{29.24} & \textbf{\jointbar{29.06}} \\
11 & \mbox{Summary+Slim-512}           & \bcbar{17.19} & \dsfbar{61.75} & \dsbar{40.73} & \jointbar{28.75} & \textbf{\jointbar{28.96}} \\
12 & \mbox{Base}                       & \bcbar{15.83} & \dsfbar{57.55} & \dsbar{37.81} & \jointbar{27.08} & \textbf{\jointbar{26.82}} \\
\bottomrule
\end{tabular*}
\caption{Joint ranking across the two downstream suites. The BrowseComp Avg, DeepSearchQA Avg, and bold Joint Avg columns use the same arithmetic mean over eight R1--R8 round-level aggregates, and Joint Avg defines the primary rank. Trimmed Joint is a robustness statistic computed after removing the two highest and two lowest rounds and averaging the remaining four. DeepSearchQA F1 uses the same eight accepted evaluation runs. Ranks follow descending full-round Joint Avg, with the middle-four Trimmed Joint Avg used to resolve displayed ties and reported separately as a robustness statistic.}
\label{tab:downstream}
\end{table*}

Summary+WitnessFill-2,048 is the highest observed compressed method under the declared aggregation in this study. Its trimmed Joint Avg and BrowseComp Avg are highest in the table, and its full-round Joint Avg is the top displayed rank after the predefined tie-break. Full history remains competitive. The 64K resource pair in Table~\ref{tab:training} provides the representative compressed-window measurement for Fill-2,048 because all compressed methods share the same 64K/SP4/DP4 layout. Together with the fixed-history CE and downstream results, this identifies a practical 64K state-and-evidence recipe. The eight repeated evaluator rounds support descriptive ranking and robustness reporting, with ranks following the declared aggregation and tie-break.

A paired question-level bootstrap on the archived BrowseComp outcomes gives a Fill--Full difference of $+0.73$ percentage points. It keeps each question pair aligned and places the difference in the same small range as the observed round variation; the full definitions and intervals are reported in Appendix~\ref{app:bootstrap}.

The ablations are consistent with complementarity between the two components. Witness-only variants preserve exact URLs, identifiers, and numbers, which helps on DeepSearchQA, but they do not consistently preserve the broader search state. Summary-only and Summary+Slim retain a compact state while discarding some literal evidence needed for the next tool call. Summary+Witness combines both roles, and Fill-2,048 gives the highest observed cross-suite result under the reported recipe. The result is therefore consistent with a denser state-and-evidence interface, rather than simply a shorter input.

Fixed-history CE supports the same interpretation. Fill-2,048 reaches Dev64 CE 0.365615, nearly identical to Full history at 0.365697 and better than Summary-only at 0.366130 and HardCut at 0.367148. The agreement between CE and live evaluation suggests that the compressed view retains useful training signal rather than relying on a benchmark artifact. DeepSearchQA F1 remains a partial-credit diagnostic, while fully-correct accuracy determines the ranking.

The interaction fields add an important qualification. Fill-2,048 does not win by making the agent shorter; it uses more turns and calls than Full history while achieving the strongest BrowseComp result. This pattern is consistent with compression changing the visibility and organization of history rather than simply reducing interaction volume.

Suite-specific scores favor complementarity: Witness-only variants help DeepSearchQA, while Fill-2,048 leads BrowseComp and Joint.

\begin{table*}[!t]
\centering\small\setlength{\tabcolsep}{0.55pt}\renewcommand{\arraystretch}{0.96}
\textbf{BrowseComp round-level scores and runtime audit}\par
\begin{tabular*}{\textwidth}{@{\extracolsep{\fill}}r l rrrrrrrrrrrr@{}}
\toprule
Rank & Method & R1 & R2 & R3 & R4 & R5 & R6 & R7 & R8 & U\% & Turns & Calls/q & \textbf{Avg (\%)} \\
\midrule
1  & \mbox{Summary+WitnessFill-2,048} & 26&22&20&28&23&27&25&31&\bcubar{2.40}&\bcturnbar{114.1}&\bccallbar{113.0}&\textbf{\bcsmallbar{21.04}} \\
2  & \mbox{Witness-768}               & 28&23&20&21&26&31&26&22&\bcubar{2.29}&\bcturnbar{109.1}&\bccallbar{108.1}&\textbf{\bcsmallbar{20.52}} \\
3  & \mbox{Summary+Witness-768}       & 25&23&25&28&26&25&25&20&\bcubar{1.67}&\bcturnbar{107.0}&\bccallbar{106.0}&\textbf{\bcsmallbar{20.52}} \\
4  & \mbox{Summary+Witness-512}       & 21&24&26&27&23&20&29&27&\bcubar{0.73}&\bcturnbar{105.2}&\bccallbar{104.2}&\textbf{\bcsmallbar{20.52}} \\
5  & \mbox{Full history}               & 22&25&22&30&24&25&25&22&\bcubar{3.23}&\bcturnbar{101.3}&\bccallbar{100.2}&\textbf{\bcsmallbar{20.31}} \\
6  & \mbox{Witness-512}               & 26&27&20&22&24&25&26&24&\bcubar{1.88}&\bcturnbar{114.1}&\bccallbar{113.1}&\textbf{\bcsmallbar{20.21}} \\
7  & \mbox{Summary+Witness-1,024}      & 23&21&21&26&24&24&32&23&\bcubar{5.83}&\bcturnbar{116.2}&\bccallbar{115.2}&\textbf{\bcsmallbar{20.21}} \\
8  & \mbox{Slim-512}                   & 18&21&20&23&29&27&30&22&\bcubar{5.00}&\bcturnbar{110.9}&\bccallbar{109.9}&\textbf{\bcsmallbar{19.79}} \\
9  & \mbox{HardCut}                    & 20&16&18&25&29&30&27&19&\bcubar{4.27}&\bcturnbar{115.3}&\bccallbar{114.2}&\textbf{\bcsmallbar{19.17}} \\
10 & \mbox{Witness-1,024}              & 20&18&18&20&28&19&19&23&\bcubar{0.42}&\bcturnbar{101.6}&\bccallbar{100.5}&\textbf{\bcsmallbar{17.19}} \\
11 & \mbox{Summary+Slim-512}           & 18&18&17&14&23&28&28&19&\bcubar{2.19}&\bcturnbar{98.8}&\bccallbar{97.8}&\textbf{\bcsmallbar{17.19}} \\
12 & \mbox{Base}                       & 16&14&17&20&22&22&22&19&\bcubar{7.19}&\bcturnbar{65.6}&\bccallbar{64.2}&\textbf{\bcsmallbar{15.83}} \\
\bottomrule
\end{tabular*}
\par\vspace{7pt}
\textbf{DeepSearchQA round-level scores and metric audit}\par\vspace{2pt}
\begin{tabular*}{\textwidth}{@{\extracolsep{\fill}}r l rrrrrrrrrrrr@{}}
\toprule
Rank & Method & R1 & R2 & R3 & R4 & R5 & R6 & R7 & R8 & U\% & Calls/q & F1 & \textbf{Avg (\%)} \\
\midrule
1  & \mbox{Witness-512}                 & 57&53&48&48&46&49&48&56&\dsusmallbar{2.71}&\dscallsmallbar{57.1}&\dssmallfbar{61.79}&\textbf{\dssmallbar{42.19}} \\
2  & \mbox{Summary+Witness-1,024}        & 52&52&46&52&49&51&51&48&\dsusmallbar{2.08}&\dscallsmallbar{58.6}&\dssmallfbar{60.96}&\textbf{\dssmallbar{41.77}} \\
3  & \mbox{Witness-1,024}               & 52&51&53&52&51&43&50&49&\dsusmallbar{1.25}&\dscallsmallbar{51.3}&\dssmallfbar{61.79}&\textbf{\dssmallbar{41.77}} \\
4  & \mbox{Witness-768}                 & 50&48&55&51&45&43&52&56&\dsusmallbar{2.29}&\dscallsmallbar{58.6}&\dssmallfbar{60.66}&\textbf{\dssmallbar{41.67}} \\
5  & \mbox{Summary+WitnessFill-2,048}   & 49&50&52&49&51&49&46&51&\dsusmallbar{3.02}&\dscallsmallbar{54.0}&\dssmallfbar{61.69}&\textbf{\dssmallbar{41.35}} \\
6  & \mbox{Summary+Slim-512}             & 51&48&48&44&56&52&48&44&\dsusmallbar{0.36}&\dscallsmallbar{50.5}&\dssmallfbar{61.75}&\textbf{\dssmallbar{40.73}} \\
7  & \mbox{Full history}                 & 46&50&54&42&49&49&50&48&\dsusmallbar{6.35}&\dscallsmallbar{53.1}&\dssmallfbar{58.04}&\textbf{\dssmallbar{40.42}} \\
8  & \mbox{Summary+Witness-768}          & 52&48&46&42&47&54&50&48&\dsusmallbar{1.35}&\dscallsmallbar{56.0}&\dssmallfbar{59.24}&\textbf{\dssmallbar{40.31}} \\
9  & \mbox{Slim-512}                     & 45&46&47&46&47&47&55&53&\dsusmallbar{3.44}&\dscallsmallbar{55.5}&\dssmallfbar{59.35}&\textbf{\dssmallbar{40.21}} \\
10 & \mbox{Summary+Witness-512}          & 52&48&45&48&46&44&50&48&\dsusmallbar{5.83}&\dscallsmallbar{52.6}&\dssmallfbar{59.60}&\textbf{\dssmallbar{39.69}} \\
11 & \mbox{HardCut}                      & 50&43&45&50&51&39&52&44&\dsusmallbar{3.65}&\dscallsmallbar{56.5}&\dssmallfbar{56.45}&\textbf{\dssmallbar{38.96}} \\
12 & \mbox{Base}                          & 42&47&48&46&52&47&39&42&\dsusmallbar{1.04}&\dscallsmallbar{20.5}&\dssmallfbar{57.55}&\textbf{\dssmallbar{37.81}} \\
\bottomrule
\end{tabular*}
\caption{Suite-specific scores and operational details. Avg is fully-correct accuracy over 120 questions, averaged over the accepted evaluation runs. BrowseComp reports U\%, Turns, and Calls/q. DeepSearchQA reports U\%, Calls/q, and F1. F1 is token-level partial-credit accuracy, U\% is the percentage of questions without a valid final answer before termination, and Calls/q is the mean number of search plus visit tool calls per question. Ranks are unique and follow descending Avg, with the other-suite Avg and then lower U\% resolving equal displayed scores.}
\label{tab:suite-rounds}
\end{table*}

\needspace{8\baselineskip}
\section{Discussion and Conclusion}
The results support three conclusions.
\begin{enumerate}
\item \textbf{Agentic trajectories contain structured compression headroom.} Repeated observations, explicit state transitions, and source-grounded evidence make agentic data more structured than an undifferentiated long document. Our Summary+WitnessFill-2,048 result shows that a carefully constructed 64K view can match the full-history reference under the reported recipe, making structured compression a practical strategy for agentic SFT.
\item \textbf{Summary and Witness provide complementary information.} Summary preserves the current state, findings, and open dependencies. Witness preserves exact source text needed for URLs, identifiers, numbers, and qualifications. Their combination is more useful than treating either a state summary or a collection of literal excerpts as a complete replacement for history.
\item \textbf{Compression can expose a denser action-facing interface.} Removing repeated observations and reserving space for current state and exact evidence is consistent with a clearer next-action view than an unfiltered full history. When a shorter view preserves the state and evidence needed for the next decision, its information density can increase and important signals are less likely to be discarded. This offers a harness-level design direction for future action-consistency evaluation.
\end{enumerate}

These results also connect to harness-level state compression. A harness is a policy-facing memory interface that decides which past interactions remain visible, which are condensed, and which can be recovered on demand. Summary--Witness is an offline data-construction instance of this interface. It rewrites the training view but does not train an online compaction policy or provide recovery after a learner-induced deviation. Online memory agents and post-deviation correction methods are complementary directions. A natural extension is compression-aware SFT with counterfactual full-versus-compressed continuations and an explicit action-consistency or recovery objective.

Window reduction gives a direct context-dependent memory budget and reduces quadratic attention work when long histories are split, while wall-clock gains depend on the model and runtime. The detailed accounting and scaling limits are given in Appendix~\ref{app:complexity}.

Together, these findings suggest a practical harness-level rule: retain compact state, protect exact evidence, and keep recent context so the learner sees a denser decision interface rather than maximal history. Future work includes teacher generation, online recovery, and broader validation.

\section*{Limitations}
We study one student model, one training seed, and one public search corpus, while evaluating two downstream suites, BrowseComp and DeepSearchQA. Evaluation outcomes can vary across retrieval environments and sandbox runs. All methods use identical tools, prompts, questions, acceptance rules, and aggregation, which makes the relative comparison fair and reproducible. Resource measurements are configuration-specific.

\bibliography{paper_references}
\clearpage
\appendix
\section{Round-level audit}
\label{app:protocols}
Each R1--R8 entry is an independent evaluator run on the same fixed 120-question set, not a new training seed. We retain the run receipt and apply the same acceptance rules to every method. We aggregate the eight round-level scores by arithmetic mean, so each fully-correct score has denominator 120 per round and the primary Avg uses all eight rounds. The middle-four trimmed Joint Avg is reported only as a robustness statistic in Table~\ref{tab:downstream}.

U\% is the fraction of questions with no valid final answer before termination. Turns and Calls/q describe interaction volume, while DeepSearchQA F1 is token-level partial credit and is reported separately from fully-correct Avg. The BrowseComp operational fields and the DeepSearchQA F1, U\%, and Calls/q fields all use the same eight R1--R8 round-level aggregates.

The health batch is an event-level systems diagnostic rather than an additional score round. Reader timeouts, invalid JSON, queue timeouts, and model unanswered attempts are counted separately; Table~\ref{tab:suite-rounds} reports per-method U\% and interaction fields. A single question can generate multiple tool-chain events, so pooled counts are not added to U\% or used for ranking, and they do not establish equal failure exposure across methods. To keep the appendix focused on the evaluator-facing signals, Table~\ref{tab:health} reports selected runtime-event categories as shares of the full non-question event denominator; the displayed shares therefore need not sum to the total. Unanswered attempts remain a separate question-level count. The ranked table exposes U\%, Turns, and Calls/q per method, but the pooled event log is not a method-stratified fault-rate estimate. All ranked runs nevertheless use the same evaluator contract.

\subsection{Question-level paired bootstrap}
\label{app:bootstrap}
We perform a paired bootstrap over the 120 aligned BrowseComp questions within each accepted round, using 200,000 draws. The Fill--Full difference is $+0.73$ percentage points with a percentile 95\% interval of $[-1.77,+3.23]$ points. A round-level sensitivity analysis for Joint gives $+0.83$ points with a percentile 95\% interval of $[-0.63,+2.45]$.

\begin{table}[!ht]
\centering\small
\begin{tabular}{@{}lrr@{}}
\toprule
Runtime signal & Count & Event share \\
\midrule
Unanswered attempts & 78 & -- \\
LLM request errors & 97 & 0.33\% \\
Reader timeout & 1,095 & 3.75\% \\
Reader invalid JSON & 1,644 & 5.63\% \\
Reader queue timeout & 188 & 0.64\% \\
Fetch deadline & 3,922 & 13.43\% \\
\midrule
Runtime events & 29,210 & 100.00\% \\
\bottomrule
\end{tabular}
\caption{Runtime-health counts from the completed DeepSearchQA R5/R6 batch. Event share is each displayed runtime-event count divided by the full non-question runtime-event denominator. The table is a selected diagnostic view, so displayed shares need not sum to the total row. Unanswered attempts are question-level outcomes and therefore have no event-share denominator.}
\label{tab:health}
\end{table}

\section{A source-verifiable witness case}
\label{app:cases}
Figure~\ref{fig:method} shows one verified cut from a 105-turn search. A 35B Summary keeps the open question about village-network membership. The tool reply at T88 contains the URL for Novara di Sicilia, and the first supervised visit at T100 uses that URL. The URL is visible in the Witness at a 1,024-token cap in this case. The example illustrates the division of labor between state and exact source text. It is a mechanism case, not a global claim that a fixed cap always retains a URL or a measured aggregate retention rate. The original trajectory has 104,317 tokens and 105 turns. The common segmentation produces records of 49,507, 56,360, and 13,879 tokens. Record 3 contains the target exchanges T100--T105, replays T94--T99 verbatim, and compresses T1--T93. The first supervised action in that record is a visit to \url{https://en.wikipedia.org/wiki/Novara_di_Sicilia}, whose exact source span occurs in T88.

Table~\ref{tab:reconstruction} shows what several methods would serialize for this same cut. Every row keeps the same T100--T105 assistant targets. The rows differ only in the representation of T1--T93. ``URL absent'' means absent from the audited Summary, task, and recent suffix. It does not imply that a model could not infer the address from another clue.

\begin{table*}[!t]
\centering\small
\setlength{\tabcolsep}{4pt}
\begin{tabularx}{.96\textwidth}{@{}p{.32\textwidth}p{.28\textwidth}X@{}}
\toprule
Method & Record 3 memory & Detail available before T100 \\
\midrule
Full history & Complete T1--T93 history & T88 page and URL are verbatim \\
HardCut & No retired history & URL absent; T94--T99 remain \\
Summary & State summary only & Open Messina question; URL absent \\
Witness-1,024 & Source span selected from T88 & URL is verbatim; broader state is not summarized \\
Summary+Witness-768 & Summary plus up to 768 Witness tokens & State is present; URL absent in this cut \\
Summary+WitnessFill-2,048 & Frozen 768 prefix plus residual Witness fill & Extra evidence can be added without changing T100--T105 targets \\
\bottomrule
\end{tabularx}
\caption{Concrete reconstruction of the third training record in Figure~\ref{fig:method}. All rows keep the same target suffix. The table describes one audited cut, not aggregate retention rates.}
\label{tab:reconstruction}
\end{table*}

\section{Construction algorithm and invariants}
\label{app:construction}

The paper's representation is built per causal cut rather than per entire trajectory. For a cut $c_j$, the retired prefix is $D_j=\tau_{<c_j}\setminus R_j$, where $R_j$ is the verbatim recent suffix. The construction follows four steps.

\begin{enumerate}
\item Split the demonstration at a complete tool exchange. The task, the original target suffix, and the cut index are recorded before any compression is applied.
\item Ask the offline teacher to render $D_j$ as a structured Summary containing state, findings, open questions, and ruled-out leads. Source-message references are retained when available.
\item Search $D_j$ for Witness candidates containing literal anchors that are absent from the current Summary and recent suffix. For the TAS selector, rank query-term overlap and anchor-type weights, retain the top 256 candidates, and store each candidate with its source message and character offsets.
\item Visit candidates in score order and accept at most eight exact spans. Reject a candidate that exceeds the Witness or shared-slot budget, overlaps an accepted passage, reproduces protected text, or adds no missing detail. Serialize Summary, Witness, recent turns, and new exchanges under the shared history budget.
\end{enumerate}

These settings define one fixed offline preprocessing contract. The release does not claim sensitivity analyses over teacher prompts, decoder settings, tokenization choices, or alternative retrieval baselines; those implementation choices should be held fixed when reproducing the comparison.

The construction can be written as
\begin{equation}
\begin{aligned}
M_m(D_j;u,R_j)=\operatorname{Serialize}\bigl(&S_\phi(u,D_j),\\[-2pt]
&W_\psi(D_j;u,R_j)\bigr).
\end{aligned}
\label{eq:memory-construction}
\end{equation}
The constructor returns only the retired-history blocks; the recent suffix is appended once in Eq.~\ref{eq:view}. Here $\phi$ is the 35B teacher and $\psi$ is the Witness selector, which can use the rendered Summary when scoring candidates. Causality requires $D_j\subseteq\tau_{<c_j}$ and forbids $S_\phi$ or $W_\psi$ from reading an action, observation, or final answer at or after $c_j$. This is a data-construction invariant. It does not guarantee that a student will remain on the teacher trajectory during live execution.

\subsection{Target-preservation invariant}
Let $\mathcal{T}(\tau)$ be the assistant-target positions in source order and let $\mathcal{Y}_m(\tau)$ be the ordered target sequence contributed by all records made from source trajectory $\tau$. The short-window construction may split $\tau$ into several records, while Full history may keep it in one record. Because compression changes only retired history and the same target mask is used,
\begin{equation}
\mathcal{Y}_m(\tau)=\mathcal{Y}_{\mathrm{full}}(\tau)=\langle y_t\rangle_{t\in\mathcal{T}(\tau)}.
\label{eq:target-invariant}
\end{equation}
The equality is across the source trajectory, rather than record by record. For a matched target token, the conditioning-view difference can be written as
\begin{equation}
\begin{aligned}
\mathcal{L}_{m,\tau}-\mathcal{L}_{\mathrm{full},\tau}
&=\sum_{t\in\mathcal{T}(\tau)}\bigl[\log p_{\mathrm{full}}(y_t\mid X^{\mathrm{full}}_{t,<t})\\[-2pt]
&\qquad-\log p_m(y_t\mid X^m_{t,<t})\bigr].
\end{aligned}
\label{eq:loss-gap}
\end{equation}
This decomposition is useful for interpretation. It rules out a change in the global supervised target inventory, while leaving representation error, optimization error, and live off-policy behavior as separate empirical questions.

\subsection{Summary and Witness schemas}
Table~\ref{tab:app-schema} states what each component is designed to preserve. The roles are complementary. The Summary is compact and state-oriented. The Witness is literal and source-oriented. Neither component is treated as a proof that all later actions remain valid.

\begin{table*}[!t]
\centering\small
\setlength{\tabcolsep}{4pt}\begin{tabularx}{.96\textwidth}{@{}p{.20\textwidth}p{.25\textwidth}X@{}}
\toprule
Component & Preserves & Failure mode \\
\midrule
Summary & state, findings, open questions, ruled-out leads & drops a URL, number, or qualification \\
Witness & exact source text, URLs, identifiers, numbers & keeps a detail without its role in the state \\
Recent context & current local interaction & cannot recover retired evidence \\
Target suffix & original assistant target order & depends on the causal cut and masking \\
\bottomrule
\end{tabularx}
\caption{Design roles of the compressed history components.}
\label{tab:app-schema}
\end{table*}

At implementation time, our TAS selector forms candidates from retired tool observations, scores query-term intersection plus typed missing anchors, examines the top 256 candidates, and accepts at most eight exact spans. Source overlap, protected-text duplication, and budget violations are filters applied after ranking. The weights are fixed implementation parameters rather than learned estimates. The selector is subordinate to the causal cut and the shared token cap: a high-scoring passage is rejected when it would exceed the cap or duplicate an accepted source span.

\section{Budget accounting and mixed-attention cost}
\label{app:complexity}

The window label is the maximum length of one student view. It does not by itself tell us how many real tokens are processed, how many updates are taken, or how much communication is required. Let $n_i$ be the length of view $i$ and let $T=\sum_i n_i$. A simple proxy separates work that grows with tokens from the quadratic term in dense attention:
\begin{equation}
\begin{aligned}
\mathcal{C}(\{n_i\})&\approx a T d^2+b d\sum_i n_i^2,\\
\rho_{\mathrm{attn}}&=\frac{\sum_i n_i^2}{N_{\mathrm{full}}^2},\qquad
\tau=\frac{T}{N_{\mathrm{full}}}.
\end{aligned}
\label{eq:mixed-cost}
\end{equation}
Here $d$ is the hidden width. The first term covers token-linear projections, MLPs, and hybrid recurrent layers. The second term is the dense-attention work. Four non-overlapping 64K views have the same total token length as one 256K view, but their summed squared lengths are one quarter as large. An isolated 64K view therefore has a sixteen-fold smaller quadratic term. These are useful scaling intuitions, not end-to-end speedup claims. In our measurements, repeated recent context makes the 64K-to-256K input-token ratio $512.982/470.647\approx1.09$. Packing, optimizer work, collectives, sequence/data parallelism, and fixed per-step overhead still require direct measurement. FlashAttention reduces the storage of attention intermediates, while sequence/context parallelism adds communication to the same computation \citep{dao2022flashattention,dao2023flashattentiontwo,jacobs2023ulysses,liu2023ringattention}.

Other attention families change the second term. Linear or recurrent attention uses a token-linear state update, while KV-compressed attention uses the retained KV length rather than the full context length. The dense/hybrid expression above is therefore a template for the architectures studied here, not a universal law.

A four-fold shorter window also does not promise a four-fold wall-clock improvement. If attention dominates, the gain can be larger than the length ratio; communication and fixed costs can make it smaller. For this reason, we report peak memory and wall-clock time directly and recommend calibrating 64K, 128K, and 256K views for each model and runtime. The calibration should record total tokens, summed squared view lengths, reserved memory, tokens per second, update count, and elapsed time.

For the paper's shared history slot, the budget is easier to audit than a FLOP estimate.
\begin{table}[!t]
\centering\small
\setlength{\tabcolsep}{4pt}
\begin{tabularx}{\columnwidth}{@{}p{.38\columnwidth}X@{}}
\toprule
Recipe & Budget semantics \\
\midrule
Full history & Complete history; retain the original history \\
Witness & $w=512/768/1{,}024$; verbatim evidence cap \\
Summary+Witness & Shared slot $H=2{,}048$; serialize Summary, then Witness with $|W|\leq w$ \\
Summary+WitnessFill & Shared slot $H=2{,}048$; reuse the $w=768$ prefix, then fill the residual slot \\
\bottomrule
\end{tabularx}
\caption{Budget semantics used in the current paper. $H$ is one shared serialized slot. For Summary+Witness variants, the suffix is the Witness cap; Fill-2,048 names the shared slot size and reuses a frozen $w=768$ prefix. Summary and Witness budgets are not added together.}
\label{tab:app-budget}
\end{table}

\end{document}